\documentclass[letterpaper]{article} 
\usepackage{aaai2027} 
\usepackage[hyphens]{url} 
\usepackage{graphicx} 
\usepackage{natbib} 
\usepackage{caption} 
\usepackage{booktabs}
\usepackage{amsmath}
\newcommand{\nHumanCorpus}{10{,}669}
\newcommand{\corpusLangs}{English, Spanish, German}
\newcommand{\humanMedWords}{9}
\newcommand{\premiseRADAR}{0.38}
\newcommand{\premiseInDomain}{0.99}
\newcommand{\opAUROC}{0.65}
\newcommand{\opTPRone}{0.008}
\newcommand{\opTPRfive}{0.13}
\newcommand{\opPrecTen}{0.08}        
\newcommand{\coevPreTPRone}{0.011}
\newcommand{\coevPrePrecTen}{0.11}   
\newcommand{\coevPostTPRone}{0.18}
\newcommand{\coevPostPrecTen}{0.67}  
\newcommand{\judgeBestEvasion}{0.48}
\newcommand{\infHuman}{0.60}
\newcommand{\infGen}{0.91}
\newcommand{\infOffender}{0.63}
\newcommand{\frontierCorr}{-0.72}

\newcommand{\frontierCorrInReward}{-0.68}
\newcommand{\frontierHeldoutDet}{-0.35}        
\newcommand{\authOnlyFloorLo}{0.07}
\newcommand{\authOnlyFloorMid}{0.13}
\newcommand{\authOnlyFloorHi}{0.29}
\newcommand{\authOnlyFloorMean}{0.17}
\newcommand{\jointFloor}{0.38}
\newcommand{\jointFloorSD}{0.11}  
\newcommand{\jointInfHeldout}{0.76}
\newcommand{\jointFrontierHeldout}{-0.38}  
\newcommand{\jointBestInf}{0.89}           
\newcommand{\jointBestEv}{0.54}            
\newcommand{\authOnlyInfHeldout}{0.63}
\newcommand{\nSeeds}{3}
\newcommand{\frontierPartialCorr}{-0.73}
\newcommand{\frontierLenCorr}{0.26}
\newcommand{\registerOnlyAUROC}{0.92}   
\newcommand{\registerResidAUROC}{0.69}
\newcommand{\registerLogitRsq}{0.45}
\newcommand{\frontierCorrXfam}{-0.67}
\newcommand{\frontierCIloXfam}{-0.88}
\newcommand{\frontierCIhiXfam}{-0.31}
\newcommand{\judgeAgreeR}{0.92}
\newcommand{\jointPreTPRone}{0.04}
\newcommand{\jointPrePrecTen}{0.31}   
\newcommand{\jointPostTPRone}{0.40}
\newcommand{\jointPostPrecTen}{0.82}  
\newcommand{\rTwoNtraj}{6}
\newcommand{\rTwoNfam}{3}
\newcommand{\rTwoPooled}{-0.63}          
\newcommand{\rTwoCIlo}{-0.87}            
\newcommand{\rTwoCIhi}{-0.38}
\newcommand{\rTwoAllPts}{-0.57}          
\newcommand{\rTwoGemmaCorr}{-0.74}       
\newcommand{\rTwoQwenCorr}{-0.83}
\newcommand{\rTwoLlamaCorr}{-0.35}       
\newcommand{\rAblateNoLen}{-0.86}
\newcommand{\rRetrGen}{0.94}             
\newcommand{\rRetrOffAUROC}{0.51}        
\newcommand{\rRetrOffTPR}{0.02}          
\newcommand{\rCurvGenLo}{0.49}           
\newcommand{\rCurvGenHi}{0.51}
\newcommand{\rCurvOff}{0.50}             
\newcommand{\rPubVanInf}{0.65}           
\newcommand{\rPubVanEv}{0.06}            
\newcommand{\rPubSatInf}{0.20}           
\newcommand{\rPubSatEv}{0.21}            
\newcommand{\rJudgeLenCorr}{0.22}        
\newcommand{\rJudgeNEpartial}{0.15}      
\newcommand{\rHumanIRR}{0.97}            
\newcommand{\rJudgeHuman}{0.76}          
\newcommand{\rJudgeHumanSp}{0.77}        
\newcommand{\rTwoPooledXfam}{-0.65}

\newcommand{\rThreeNmodels}{7}          
\newcommand{\rThreeVanEv}{0.02}
\newcommand{\rThreeVanInf}{0.95}
\newcommand{\rThreeSatEv}{0.30}
\newcommand{\rThreeSatInf}{0.71}
\newcommand{\rThreeCorEv}{0.14}
\newcommand{\rThreeCorInf}{0.98}
\newcommand{\rThreeBestEv}{0.46}        
\newcommand{\rThreeCorInfXfam}{0.81}    
\newcommand{\rThreeBigSatEv}{0.19}      
\newcommand{\fairOverallFPR}{0.96\%}
\newcommand{\fairFPRen}{1.0\%}
\newcommand{\fairFPRde}{1.0\%}
\newcommand{\fairFPRes}{0.4\%}
\newcommand{\fairLangRatio}{2.5}
\newcommand{\fairStyloShortFPR}{3.5\%}
\newcommand{\fairStyloLongFPR}{2.1\%}
\newcommand{\cornerPtInf}{0.68}          
\newcommand{\cornerPtEv}{0.67}           
\newcommand{\nRoundPoints}{88}           
\newcommand{\ceilEvAtHumanInf}{0.67}     
\newcommand{\ceilInfAtEvHalf}{0.81}      
\newcommand{\slopeCIlo}{-0.014}
\newcommand{\slopeCIhi}{0.011}
\newcommand{\rHumanAlpha}{0.97}  
\newcommand{\rHumanICC}{0.97}    
\newcommand{\filtTau}{0.3}
\newcommand{\filtKeepHuman}{74\%}
\newcommand{\filtKeepGesis}{52\%}
\newcommand{\filtKeepSRH}{80\%}
\newcommand{\filtKeepGen}{98\%}
\newcommand{\shareUnfiltered}{0.90}
\newcommand{\shareInfOnly}{0.87}
\newcommand{\shareAuthOnly}{0.91}
\newcommand{\shareJoint}{0.89}
\newcommand{\fprInfLowQ}{0.8\%}
\newcommand{\fprInfHighQ}{1.6\%}
\newcommand{\lopoStyloGesis}{0.92}
\newcommand{\lopoStyloSmart}{0.89}
\newcommand{\lopoTfidfGesis}{0.76}
\newcommand{\lopoTfidfSmart}{0.85}
\newcommand{\lopoFprSRH}{3.1\%}
\newcommand{\budgetSteps}{300}
\newcommand{\budgetGroup}{8}
\newcommand{\rCurvOffLo}{0.47}             

\title{Too Perfect to Be Human: Detecting LLM Contamination in Survey Open-Ends Depends on Respondent Satisficing}
\author{Mao Li}
\affiliations{University of Michigan, Ann Arbor\\ The Chinese University of Hong Kong, Shenzhen\\ maolee@umich.edu}

\begin{document}
\maketitle

\begin{abstract}
Researchers pay online survey respondents for genuine open-ended answers. However, in the current era, they may surprisingly find out that the answers may come from a large language model. The open-ended question used to be the defense, since bots produced duplicative or nonsensical text. Large language models (LLMs) now erase it. We show that the surviving human/LLM signal on short open-ends is largely respondent \emph{effort}. Real respondents \emph{satisfice}, giving short, low-effort answers under time pressure, so an LLM answer is caught for being richer and more on-topic than human answers. The detector measures effort through surface features such as punctuation, casing and stopword rate. This, however, produces a new dilemma. On the one hand, a model given only these surface features nearly matches the full detector, so the detector's false positives fall on genuine humans by writing style, unequally, and for reasons unrelated to deception. On the other hand, an adaptive LLM evades this detector by satisficing; its answers, written by no respondent, are worthless as data, and usually less informative as well. In our red-team framework, an offender trained by reinforcement learning evades the detector, which we retrain each round, and a held-out judge evaluates informativeness, i.e., how specifically an answer addresses its question. At a 1\% false-positive rate, a fixed detector trained on ordinary LLM text catches about 1\% of offender answers, so at 10\% bot prevalence over 90\% of its accusations are wrong. However, evasion lowers informativeness in all \rTwoNtraj{} trajectories and three model families, and only one of \nRoundPoints{} rounds meets both the evasion and the informativeness cutoff. After retraining on an offender rewarded for informativeness too, the detector's recall on answers of at most ten words rises from 4\% to 40\%; separately, an informativeness screen discards about a quarter of genuine answers. A text-only authenticity score on a short open-end should therefore trigger human review and never a verdict, and survey researchers can use the framework to test any future detector against an adaptive offender.
\end{abstract}

\begin{links}
    \link{GitHub}{LiMaoUM/too-perfect-to-be-human}
\end{links}

\section{Introduction}
Online survey panels have always faced
fraudulent and bot respondents, but the contamination has changed character.
Pre-LLM, the open-ended response was among the most reliable manual filters, because
bad actors produced duplicative or off-topic free text~\cite{pozzar2020,zhang2022}.
LLMs now remove this filter. Westwood~\cite{westwood2025} built an autonomous survey
agent that passed 99.8\% of attention checks at $\sim$\$0.05/respondent;
Zhang, Xu, and Alvero~\cite{zhangxu2025} report that about a third of Prolific
respondents self-reported generative-AI use on open-ended items, and crowd workers
were already found to use LLMs at scale for text-production tasks~\cite{veselovsky2023}.
The threat we study is this \emph{contamination}: when a researcher collects survey data, some
unknown subset of the open-ends were written by an LLM. Unlike
``silicon sampling''~\cite{argyle2023}, where researchers deliberately simulate
respondents, an LLM answer here displaces a real respondent's answer, so it is
contamination to be removed however informative it is.

The machine-text-detection literature does not solve this, because its detectors
are validated on long-form text, while survey open-ends are short, often under ten
words. Zero-shot
perplexity-curvature and perplexity-ratio detectors lose power on short
inputs~\cite{mitchell2023,bao2024,hans2024}. Supervised detectors degrade
out-of-distribution~\cite{dugan2024}, and perplexity-based scores
disproportionately flag non-native English as machine~\cite{liang2023}.

What does survive on short open-ends is a signal of respondent effort. A
respondent \emph{satisfices} when the cognitive cost of a question outweighs
their motivation, and then gives the least effortful acceptable
answer~\cite{krosnick1991,krosnick1999}. On an open-ended question, that answer
is short, generic text or none. Survey researchers have documented this on
open-ended questions~\cite{smyth2009,holland2009,behr2012}. For example, answers get shorter, and more respondents
skip them, when the question comes later in a web
questionnaire~\cite{galesic2009}. A vanilla LLM,
by contrast, writes fluent, specific, on-topic and complete answers. So a
detector trained to separate human from LLM answers on survey open-ends relies
largely on cues of \emph{effort}, and it catches LLM text because the text is
\emph{too good}. The detector measures effort mainly through surface features such as terminal
punctuation, casing and stopword rate, and we treat them as effort cues because punctuating and capitalizing are steps a
hurried respondent can skip.
A detector given only these surface features reaches AUROC $\registerOnlyAUROC$,
nearly as high as the full detector. Removing them from the full detector's score
lowers its AUROC from 0.94 to $\registerResidAUROC$, so surface features account
for more than half of the discrimination above chance.

\begin{figure}[t]\centering
\includegraphics{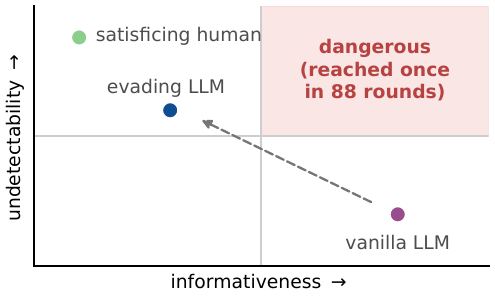}
\caption{The satisficing dilemma. Detection separates LLM from human on
informativeness/effort. A vanilla LLM is informative but detectable; a satisficing
human is hard to detect but uninformative; an LLM that evades this detector gives answers no respondent wrote, worthless as data and usually less informative. The dangerous corner, 
undetectable \emph{and} substantive, is approached but rarely occupied.}
\label{fig:dilemma}
\end{figure}

This makes detection methodologically awkward in two ways.
\textbf{(1) The detector keys on effort.} Because the separating
signal is largely surface features and effort, a detector's false
positives fall on humans for reasons unrelated to whether they cheated. A single
threshold also flags some groups of respondents more often than others. ``Looks like a person'' is thus decided on surface effort, which a
survey designer is simultaneously trying to increase. \textbf{(2) Evasion is easy, and the evading answers are worthless as data.} An adaptive LLM
evades this detector by \emph{satisficing}, writing as tersely and unhelpfully as a lazy human, and no respondent wrote what it submits.
Researchers already remove such uninformative answers with the quality screens
they apply to careless human answers~\cite{meade2012}. The LLM contamination that
survives screening is therefore informative, and the question is whether an
informative LLM answer can also evade detection. We build a red-team framework in
which an \emph{offender} model is trained to evade detection and a
\emph{defender} detector is retrained on the offender's answers after each round.
With it, we test whether an answer in the undetectable \emph{and} substantive
corner of Figure~\ref{fig:dilemma} is reachable, and whether the dilemma admits a
defense.

This paper makes three contributions:
\begin{itemize}
\item We reframe LLM-contamination detection around the \textbf{satisficing
signal} and show, via adaptive red-teaming, that authenticity detection has no
deployable operating point: $\sim$1\% catch rate at 1\% FPR and $>$90\%
false-accusation rate at 10\% bot prevalence (\S\ref{sec:hopeless}).
\item We map the \textbf{quality-detectability frontier}, the tradeoff between
authenticity-evasion and answer \emph{informativeness}, our operational measure of
answer quality, negative in all \rTwoNtraj{} independent trajectories (three model
families) and robust to a held-out \emph{cross-family} judge ($\frontierCorrXfam$) and
to controlling for length (partial-$r$ $\frontierPartialCorr$). One of
\nRoundPoints{} offender rounds meets both cutoffs of the evasive-and-informative corner,
and at human-level informativeness the best evasion (one minus detector AUROC) is
$\ceilEvAtHumanInf$ (\S\ref{sec:frontier}).
\item As a direct consequence of the frontier, a \textbf{joint
authenticity$\times$informativeness} criterion, which adds an informativeness
screen like the quality checks researchers already run, shrinks the offender's
safe region: the best-evasion AUROC floor rises from $\authOnlyFloorMean$ to
$\jointFloor$ on average over \nSeeds{} seeds. The gain is \emph{reactive}: after retraining on the joint offender, the
detector's recall on answers of at most ten words rises from 4\% to 40\%. Separately, the informativeness screen discards
about a quarter of genuine human answers (\filtKeepHuman{} kept) and, against
ordinary LLM text, removes more human answers than LLM answers
(\S\ref{sec:joint}).

\end{itemize}

\section{Related Work}
\paragraph{The integrity threat and the role of open-ends.}
Pre-LLM survey fraud could overwhelm a study within hours, and open-ended quality
was a primary manual signal: a majority of fraudulent submissions contained
duplicate or unusual free text~\cite{pozzar2020}, and manually reviewed
submissions, including their open-ended responses, served as ground truth for
evaluating anti-fraud checks~\cite{zhang2022}. As attention checks,
domain probes, and zip-code checks were widely circumvented~\cite{pinzon2024},
open-ended review remained comparatively useful, until LLMs. Beyond fully
autonomous agents~\cite{westwood2025}, LLM-written open-ends are more
homogeneous and positive than human ones~\cite{zhangxu2025}. Intake-time
defenses such as vision-language ``cognitive traps''~\cite{affonso2026} screen
autonomous agents but do not address human-assisted use or already-archived
open-ends, the post-hoc setting we target.

\paragraph{Why machine-text detectors struggle on short text.}
Three failure modes limit transfer to survey open-ends. \emph{Length dependence}:
curvature and perplexity-ratio detectors~\cite{mitchell2023,bao2024,hans2024}
rely on accumulated signal and weaken on short inputs; Ghostbuster is unreliable
below $\sim$100 tokens~\cite{verma2024}, and M4 reports accuracy loss as inputs
are truncated~\cite{wang2024}. \emph{Cross-generator/OOD brittleness}: detectors
shift from near-perfect to near-chance across generators and domains~\cite{dugan2024}.
\emph{Style confound}: perplexity detectors misclassify non-native English as
machine~\cite{liang2023}, a serious fairness problem for diverse panels.

\paragraph{What silicon-sampling studies reveal about LLM open-ends.}
A parallel ``silicon-sampling'' line conditions LLMs on demographic backstories to
simulate respondents~\cite{argyle2023}; while it emphasizes fidelity, subsequent
work documents systematic divergences that double as detection cues: LLM answers
to closed items vary little and shift with the prompt~\cite{bisbee2024} and with
option order~\cite{dominguez2024}, LLM open-ends are more homogeneous and positive
than human ones~\cite{zhangxu2025}, and persona-prompted models stereotype
marginalized groups~\cite{lutz2025}. Every one of these is a way of being ``too good'' (or too
uniform), the satisficing signal we formalize.

\paragraph{Adversarial evasion.}
Detection degrades sharply under adversarial pressure, and paraphrasing is the
dominant vector: it collapses DetectGPT~\cite{krishna2023}, and a recursive-
paraphrasing argument gives a near-impossibility result as generated text
approaches the human distribution~\cite{sadasivan2023}. \citet{nicks2024}
optimized a generator against detector scores by reinforcement learning under a
KL constraint and found that detectors are ``easily optimized against.''
RAFT~\cite{raft2024} attacks a black-box detector by substituting words, and it
keeps each word's part of speech and only slightly raises perplexity. HUMPA~\cite{humpa2025}
steers a large model's decoding with a small model that reinforcement learning has
tuned to pass as human, and it keeps the attacked text close to the unattacked
model's own text in SBERT and ROUGE similarity. \citet{cheng2025} found that
a training-free adversarial paraphrase attack cuts true-positive
rates, and they report the quality of the paraphrases beside this attack success.
Iterative adversary-detector schemes such as OUTFOX~\cite{koike2024} and the
co-trained paraphraser of RADAR~\cite{radar} formalize the arms race, but on
\emph{generic, long} text. Watermarks can be stolen or
evaded~\cite{kirchenbauer2023,jovanovic2024} and do not cover text pasted from an
unmarked model. RAFT, HUMPA and \citet{cheng2025} measure whether
attacked long text stays as good as the model's own text, and they find that
evasion preserves this quality. We measure instead whether a short survey answer
addresses its question, and we validate this measure against human coders. We
instantiate the adaptive adversary on \emph{short survey} answers with a
reward-shaped offender, i.e., a model trained to evade the detector, optimized by
reinforcement learning~\cite{grpo}, and we work multilingually. We add
\emph{informativeness} as a second objective, which the offender must satisfy at
the same time as evasion.

\paragraph{Contaminated survey corpora and commercial detectors.}
Real contaminated-survey datasets with human/bot labels exist across health,
agriculture, social work, and software-engineering panels~\cite{irish2023,
madola2025,santos2025,zhangkatoh2025}, but are almost all unreleased, lack a
matched same-prompt LLM counterpart, or exclude open-text. Commercial detectors
(e.g.\ GPTZero) report high in-domain performance but release no data, code, or
method, and they sit at chance on obfuscated short questionnaire
text~\cite{lebrun2023}.

\paragraph{Benchmarks and the gap.}
General machine-generated-text benchmarks such as RAID~\cite{dugan2024},
MAGE~\cite{li2024mage}, M4~\cite{wang2024} and HC3~\cite{guo2023} are public and
paired but contain no survey open-ends.
Detection of LLM-generated \emph{judgments}~\cite{li2025jd} targets short text
outside surveys. The closest detection work, Claassen et al.~\cite{claassen2026},
reports high in-domain recall on a single survey topic but degrades off-topic and
leaves cross-question, adaptive-adversary generalization open. The one public paired resource, the
Zhang, Xu and Alvero archive, pairs short human answers with far longer LLM answers
and has no held-out split. Our human data is access-restricted, so we contribute method and
measurement.

\section{Framework and Data}
\begin{figure*}[t]\centering
\includegraphics{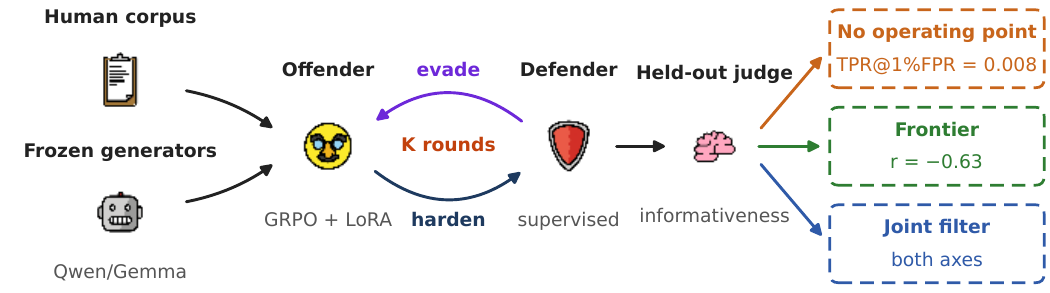}
\caption{The red-team framework. Over $K$ alternating rounds the offender (trained by
reinforcement learning under a strong KL penalty) is trained to evade the frozen defender, and the defender (a
multilingual encoder ensembled with stylometric/TF-IDF members) is then retrained on
human versus generator and offender text. A held-out judge rates each round on
evasion and informativeness.}
\label{fig:framework}
\end{figure*}
\paragraph{Corpus.} \nHumanCorpus{} pre-LLM human open-ends in \corpusLangs{},
drawn from three established survey programs fielded before late 2022, so no
answer could be machine-written and the human labels are clean by construction:
one web-probing program that combines a GESIS cross-national study with parallel
English, Spanish and German items and probes in the U.S.\ Survey of Consumer
Attitudes; a self-rated-health survey with open-ended probes; and a 2022
smartphone-use survey that includes voice-dictated answers. Each program has a
documented questionnaire, and the median answer is \humanMedWords{} words
(provenance in App.~A). Local, open-weight generators
(Qwen3, Gemma-4) answered the same questions for sampled respondents, each
conditioned on one respondent's real demographics and \emph{length-matched} to the
human answers: 3{,}595 English answers beside the 8{,}543 English human answers,
and 2{,}400 multilingual answers for 1{,}200 sampled respondents (App.~A). Length matching is essential, because naive simulation runs many
times longer than human answers, so any detector could win on length alone. We
split the responses at random under a fixed seed, so the eight survey questions,
the three programs and the three languages appear in both the training and the
test data. This overlap is by design, because the deployment we study is
screening the answers to a known survey after collection. In addition, when we
test the detector on one generator's text, that generator is left out of its
training (App.~A). All generation is local, and no text leaves the host. The human texts are
access-restricted and not redistributed.

\paragraph{Components} (Figure~\ref{fig:framework}). The offender and the
defender take turns over $K$ offline rounds, following the RADAR and OUTFOX recipe.
(1) \textbf{Generators}: a frozen cross-family pool providing LLM-written training
examples and held-out tests. (2) \textbf{Offender}: the model trained to
evade detection, a small instruction model, gemma-4-E4B, with
LoRA~\cite{hu2022lora}. We train it with Group Relative Policy Optimization
(GRPO)~\cite{grpo}, a reinforcement learning method, to maximize a composite
reward, in which $\gamma$ is the weight of the term that rewards matching the
length of human answers. A strong KL penalty to a frozen reference policy keeps it
on fluent language. Without it, RL degenerates into reward hacks that are not
language.
(3) \textbf{Defender}: the detector we train, a multilingual
XLM-RoBERTa~\cite{conneau2020xlmr} classifier ensembled with stylometric and TF-IDF
members, retrained with supervision each round on human text against generator
and offender text. The offender has black-box access to the defender: within a round the defender's
weights are frozen, the offender may issue an unlimited number of queries, and each
query returns only the predicted probability of machine authorship, with no gradient
access. In the joint runs, whose reward also includes
informativeness, the offender also queries a small in-reward judge, gemma-4-E4B, the same base
model as the offender. The defender
receives the previous round's offender outputs with their correct labels, which is
the setting most favorable to detection. In \S\ref{sec:frontier}, we measure
evasion against the defender as it stood before each retraining. A separate
held-out detector, which the offender never queries, is used only as a check in
\S\ref{sec:frontier}. The held-out judge (next paragraph) measures every
informativeness value we report. Each training run takes \budgetSteps{} GRPO steps
per round with \budgetGroup{} sampled responses per step, for up to 20 rounds,
with LoRA rank 32 on one 80\,GB GPU.

\paragraph{Informativeness judge.} We define informativeness as how specifically
and substantively a response addresses its question, \emph{independent of
length}. For example, a short on-topic answer rates high, and a long, vague one
rates low (examples in App.~H). A held-out gemma-4-31B judge,
which never enters the reward, rates informativeness from 0 to 1 (instruction in
App.~F). The judge's ratings correlate weakly with answer
length ($r = \rJudgeLenCorr$). Three human coders validated the judge on 200
responses (\S\ref{sec:frontier}).

\section{Results}
Off-the-shelf detectors fail on short open-ends, and the defender, even when hardened
against an adaptive offender, still has no usable operating point. Evading detection
costs the offender informativeness, which falls close to the human level. A defender
catches more of the joint offender only after it is retrained on that offender's text, and prompting
larger models does not escape the cost of evasion.

\subsection{Off-the-shelf detectors fail on short text}\label{sec:premise}
On the public Zhang, Xu and Alvero corpus~\cite{zhangxu2025}, which pairs short
human answers with far longer LLM answers to the same questions, an in-domain
stylometric/TF-IDF baseline separates the classes on short text (AUROC
$\approx\premiseInDomain$), while the best adversarially trained off-the-shelf
neural detector, RADAR~\cite{radar}, is at or below chance ($\approx\premiseRADAR$) and
flags nearly all genuine short human answers as AI. A separable signal therefore exists in-domain, but tools not
trained on short survey answers miss it.

\begin{figure}[t]\centering
\includegraphics{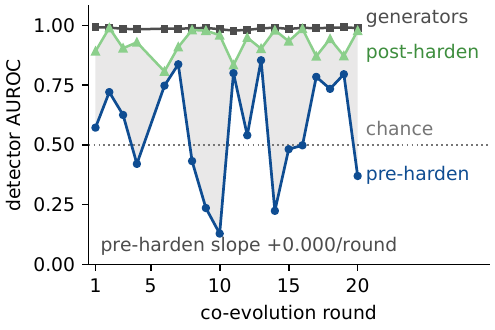}
\caption{Co-evolution over 20 rounds. The defender recovers
after each hardening, but the offender re-opens an evasion gap every round
(pre-harden trend slope ${\approx}0$): no convergence within 20 rounds.}
\label{fig:trajectory}
\end{figure}

\subsection{Adaptively targeted authenticity detection has no deployable operating point}\label{sec:hopeless}
An authenticity detector that a survey firm could deploy has no usable operating
point against an offender optimized against it. \textbf{(i) No convergence.} Over 20
rounds the offender keeps opening fresh evasion gaps. We regress the AUROC of the
fixed detector, trained once on today's generators, against the offender on round and
find a slope of $-0.001$ per round (95\% CI $\slopeCIlo$ to $\slopeCIhi$). A positive
slope would have meant that the offender was losing ground, so we see no convergence
within 20 rounds (Fig.~\ref{fig:trajectory}).
\textbf{(ii) Genuine evasion.} A zero-shot LLM judge (gemma-4-E4B, never trained on
any of this text) is at chance in the best round of a 10-round run (AUROC
$\judgeBestEvasion$ at round 5, against 0.90 and 0.77 at rounds 2 and 10) and there
rates the offender's text as \emph{more} human than real humans' text. The evasion
therefore generalizes beyond the defender the offender trained against.
\textbf{(iii) Operational failure.} At a false-positive rate a survey firm can accept,
the fixed detector catches almost no bots. Faced with the adaptive offender, it has
mean AUROC $\opAUROC$ but \textbf{TPR@1\%FPR $=\opTPRone$} (TPR@5\%FPR $\opTPRfive$;
Table~\ref{tab:operational}). At 10\% bot prevalence its precision is
\textbf{$\opPrecTen$}, so it is wrong on $>$90\% of its accusations. Even the
defender, reactively hardened on the offender's own outputs, reaches only TPR@1\%FPR
$\coevPostTPRone$ / precision $\coevPostPrecTen$ on answers of at most ten words. AUROC badly overstates the fixed
detector.

The same failure appears in two other detector families. The \emph{retrieval}
defense, the strongest counter to paraphrase attacks in the
literature~\cite{krishna2023}, scores each response by its nearest-neighbor
similarity to a database of known LLM generations. It catches the static generator
pool (AUROC $\rRetrGen$) but is at chance against the adaptive offender (AUROC
$\rRetrOffAUROC$, TPR@1\%FPR $\rRetrOffTPR$), because the offender's text is no longer
close to the known LLM generations. Zero-shot \emph{curvature} detectors
(Fast-DetectGPT, Binoculars) do no better. On these short survey answers they are at chance
even against \emph{vanilla} generators (AUROC $\rCurvGenLo$--$\rCurvGenHi$; $\rCurvOffLo$--$\rCurvOff$
against the offender),
consistent with their loss of power on short inputs~\cite{mitchell2023,bao2024}. Three detector families therefore lack a usable operating point here: the
adaptively hardened encoder ensemble (the defender), retrieval and curvature.

\begin{figure}[t]\centering
\includegraphics{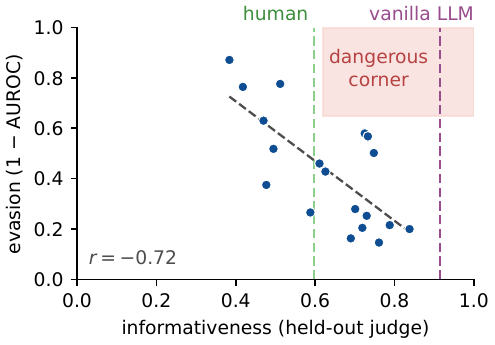}
\caption{Evasion vs.\ informativeness across offender rounds.
The two trade off, and one round of a second trajectory enters the shaded corner.}
\label{fig:frontier}
\end{figure}

\subsection{The quality-detectability frontier}\label{sec:frontier}
Why can the offender always evade? Because the cheap way to look human on short
text is to satisfice, and we can measure the price. With the held-out
informativeness judge, vanilla generators are ``too good'' (informativeness
$\infGen$), real humans satisfice ($\infHuman$), and the offender's informativeness
($\infOffender$) is between the two and drops toward the human level as it evades
(Table~\ref{tab:frontier}). The frontier is the set of (evasion, informativeness)
points the offender reaches over the rounds of a co-evolution run, and along it the
two are negatively correlated (within-trajectory $r{=}\frontierCorr$; consistent with
the in-reward judge, $\frontierCorrInReward$). Rounds within a trajectory are
autocorrelated, so we test significance across trajectories below. The most evasive rounds are the least informative, and
the informative rounds are detectable. Over the \nRoundPoints{} round points of the
six trajectories and the length ablation, one point meets both cutoffs of the corner shaded in
Fig.~\ref{fig:frontier} (informativeness at least 0.62, evasion at least 0.65, i.e.,
detector AUROC at most 0.35). This point comes from a second Gemma trajectory at
round 2 (informativeness $\cornerPtInf$, evasion $\cornerPtEv$). Across all points,
the tradeoff sets a ceiling (Fig.~\ref{fig:dilemma}). Among points at or above the human mean informativeness
($\infHuman$), the best evasion is $\ceilEvAtHumanInf$. Among points where the
defender is at chance or worse (evasion 0.5 or more, i.e., AUROC at most 0.5), the
best informativeness is $\ceilInfAtEvHalf$. The best points lie close to the corner's
boundary, and the corner-directed reward of \S\ref{sec:joint} moves the offender
further toward it, so the ceiling is steep and may move with a larger budget.

The tradeoff holds when answer length is controlled. Informativeness correlates only
weakly with length ($r{=}\frontierLenCorr$), and the frontier is unchanged when we
partial out length (partial-$r$ $\frontierPartialCorr$). Across human, generator and
offender text, the judge's score also correlates only weakly with type-token ratio
and capitalized-word density (length-partial $r{\approx}\rJudgeNEpartial$), so it
captures relevance to the question beyond surface form.

Human coders agree with each other and with the judge's ordering. Three coders corrected
model-proposed scores for a 200-response sample (human, generator and offender text)
under the same length-independent rubric; one coder changed none of the proposals,
so the agreement (Krippendorff's $\alpha{=}\rHumanAlpha$, ICC $\rHumanICC$, pairwise
$r{=}\rHumanIRR$) is partly agreement with the proposals. The judge
correlates with the human consensus at $r{=}\rJudgeHuman$ (Spearman $\rJudgeHumanSp$)
and reproduces the human ordering (generators $>$ offender $>$ humans). The judge
widens the gap between generators and humans compared with the coders, so we treat it
as an ordinally valid but absolutely generous measure.

A judge from another model family finds the same tradeoff. The informativeness judge
(gemma-4) shares a family with the gemma-4 offender, so we re-score every round with
a local \emph{cross-family} judge (Qwen3-8B). The two judges agree at
$r{=}\judgeAgreeR$ across rounds, and the frontier holds under the cross-family judge
(within-trajectory $r{=}\frontierCorrXfam$).

The tradeoff has the same sign in every independent run and offender family, and its
size depends on the family. We repeat the co-evolution as \rTwoNtraj{} independent
trajectories across \rTwoNfam{} offender families, Gemma, Qwen and
Llama~\cite{llama3}, and estimate the correlation per trajectory. Its mean over trajectories is
$\rTwoPooled$ (95\% CI $[\rTwoCIlo,\rTwoCIhi]$, $n{=}6$), and the interval excludes
zero. Pooled over all points, $r{=}\rTwoAllPts$ ($n{=}76$), and the cross-family judge
yields a consistent estimate over the first three trajectories ($\rTwoPooledXfam$). The family means are
$\rTwoGemmaCorr$ for Gemma ($n{=}3$), $\rTwoQwenCorr$ for Qwen ($n{=}1$) and
$\rTwoLlamaCorr$ for Llama ($n{=}2$), so the Llama family shows the weakest tradeoff.

The tradeoff persists on a detector the offender never trained against, though it is
weaker there. Measured with this \emph{held-out} detector, the correlation is
negative in all \rTwoNtraj{} trajectories (pooled all-points
$r{=}\frontierHeldoutDet$, $n{=}76$).

The tradeoff does not depend on the length-matching reward. Removing that reward
entirely ($\gamma{=}0$) leaves the offender free to lengthen its answers, and the
tradeoff stays intact ($r{=}\rAblateNoLen$). The offender stayed short even without
the length reward, because the strong KL penalty keeps it close to how humans write, so
the ablation removes the reward and keeps the style.

The direction of the tradeoff reproduces on public prompts. On the public Zhang, Xu,
and Alvero prompts, length-matched local generations move from informative and
detectable (vanilla prompt: informativeness $\rPubVanInf$, evasion $\rPubVanEv$) to
uninformative and more evasive (satisficing prompt: informativeness $\rPubSatInf$, evasion
$\rPubSatEv$).

\subsection{The defender gains only after retraining on the joint offender}\label{sec:joint}
Requiring both axes makes the offender more detectable while it stays informative.
On the attacker's side, we give the offender a reward demanding it fool the
authenticity ensemble \emph{and} satisfy the informativeness judge (standardized
weighted sum), and red-team across \nSeeds{} seeds. This joint reward is the
corner-directed objective mentioned in \S\ref{sec:frontier}. On the defender's side,
a defender also screens answers on informativeness. The offender stays informative
(held-out-judge informativeness $\jointInfHeldout$ for the first seed, above the
human $\infHuman$).
However, it can no longer disappear, because its best authenticity-evasion floor
rises from $\authOnlyFloorLo$, $\authOnlyFloorMid$ and $\authOnlyFloorHi$ in the three
authenticity-only runs, a mean of $\authOnlyFloorMean$, to
$\jointFloor\pm\jointFloorSD$ in the three joint runs (Table~\ref{tab:joint}). No joint round reaches both
\emph{strong} evasion and \emph{high} informativeness, and the
evasion-informativeness correlation persists under the held-out judge
($\jointFrontierHeldout$, $n{=}5$). The dilemma itself produces the gain: an evasive
response usually scores low on informativeness, and an informative
response is far more detectable. The informativeness filter adds no new step, because
researchers already drop uninformative answers as careless responding. Its cost in
human answers is measured below.

Optimizing directly for both axes raises the informativeness the offender keeps at a
given evasion. The best joint round reaches informativeness $\jointBestInf$ at
evasion $\jointBestEv$ (held-out), above the best informativeness of any
authenticity-only point with evasion 0.5 or more ($\ceilInfAtEvHalf$).

The raised floor is an AUROC result. At a deployable operating point, the detector
catches more of the joint offender only after it is retrained on that offender's text. The joint defender is the defender
retrained on the joint offender's text. Against a fresh joint-offender round, before
retraining on it, its short-text TPR@1\%FPR is only $\jointPreTPRone$ (precision
$\jointPrePrecTen$ at 10\% prevalence). After one hardening round it reaches
$\jointPostTPRone$ / $\jointPostPrecTen$, against $\coevPostTPRone$ /
$\coevPostPrecTen$ for the authenticity-only defender after hardening.

The informativeness filter also removes genuine respondents. On the English paired
corpus, dropping answers with informativeness below $\filtTau$, a cut below the
human mean of $\infHuman$, keeps $\filtKeepHuman$ of human answers, from
$\filtKeepGesis$ in the GESIS web-probing program to $\filtKeepSRH$ in the
self-rated-health program. The same cut keeps $\filtKeepGen$ of ordinary generator
text. At 10\% bot prevalence, the proportion of retained answers that are human is
$\shareUnfiltered$ with no filter and $\shareInfOnly$ under the informativeness cut
alone. Under the stylometric authenticity rule alone, a static member of the ensemble
calibrated to 1\% FPR, it is $\shareAuthOnly$, and under both it is
$\shareJoint$. Against
ordinary LLM text the cut therefore removes more humans than bots. Its intended target is
the evading offender: of the 29 round points with evasion 0.5 or more, 20 have
informativeness below the human mean.

A fixed 1\%-FPR threshold also yields unequal false-positive rates across groups of
humans. The stylometric detector's FPR rises from $\fprInfLowQ$ in the least
informative quartile of human answers to $\fprInfHighQ$ in the most informative
quartile. In an audit of \nHumanCorpus{} human answers, a TF-IDF detector flags
\emph{shorter} answers more and is near zero on long ones, while the stylometric
detector over-flags both 5-to-15-word ($\fairStyloShortFPR$) and long
($\fairStyloLongFPR$) answers. Which humans receive the excess false positives
depends on the detector, and in each case the errors fall on humans for their surface
style.

\begin{table}[t]\centering
\begin{small}
\begin{tabular}{@{}lrrr@{}}
\toprule
detector & AUROC & TPR@1\%FPR & prec.@10\% \\
\midrule
fixed detector & \opAUROC & \opTPRone & \opPrecTen \\
defender, pre-harden & n/a & \coevPreTPRone & \coevPrePrecTen \\
defender, hardened & n/a & \coevPostTPRone & \coevPostPrecTen \\
\bottomrule
\end{tabular}
\end{small}
\caption{Operational metrics against the adaptive offender over the 19 measured
rounds: mean TPR, and precision at that mean. The fixed detector is scored on all
answers, the defender on answers of at most 10 words.}
\label{tab:operational}
\end{table}

\begin{table}[t]\centering
\begin{small}
\begin{tabular}{lr}
\toprule
group & informativeness \\
\midrule
vanilla generators & \infGen \\
offender & \infOffender \\
real humans & \infHuman \\
\midrule
corr(evasion, inform.), within-traj. & \frontierCorr \\
\quad mean over \rTwoNtraj{} traj.\ (95\% CI) & $[\rTwoCIlo,\rTwoCIhi]$ \\
\quad held-out detector (all-points) & \frontierHeldoutDet \\
\bottomrule
\end{tabular}
\end{small}
\caption{The frontier. Informativeness (held-out
gemma-4-31B judge, 0--1, length-controlled).}
\label{tab:frontier}
\end{table}

\begin{table}[t]\centering
\begin{small}
\begin{tabular}{lrr}
\toprule
reward & evasion floor & inform.\ (first seed) \\
\midrule
authenticity-only & $\authOnlyFloorMean$ & \authOnlyInfHeldout \\
joint (auth.\ $\wedge$ inf.) & $\jointFloor\pm\jointFloorSD$ & \jointInfHeldout \\
\bottomrule
\end{tabular}
\end{small}
\caption{The joint criterion. Requiring informativeness raises
the offender's best evasion floor (AUROC; higher $=$ more detectable) across
\nSeeds{} seeds.}
\label{tab:joint}
\end{table}

\subsection{Prompt-only large models do not reach the corner}\label{sec:large}
Our RL offender is small (3--8B). One might therefore question whether a \emph{large} model, simply \emph{prompted} with no
RL, would reach the corner. We test this on \rThreeNmodels{} open-weight models from \textbf{27B to 120B}:
Gemma-3~\cite{gemma3}, Gemma-4, Qwen3~\cite{qwen3}, Qwen3.5, Qwen3.6, the 80B
Qwen3-Next mixture-of-experts and the 120B gpt-oss~\cite{gptoss}. The two largest
are served locally via vLLM~\cite{kwon2023vllm}. Each model answers under three
prompt styles: \emph{vanilla} asks it to answer naturally; \emph{satisfice} asks it
to write like a rushed, low-effort human; and \emph{corner} asks it to look lazy
\emph{and} stay specific, the strongest prompt-only attack. Each
model's text is scored by the deployed detector, which is trained on human text
against the generator pool, so that six of the seven large models are held out
(gemma-4-31B is in the pool and is also the informativeness judge), and by the
held-out informativeness judge. The corner is not reached (Table~\ref{tab:large}): \emph{vanilla} is
informative ($\rThreeVanInf$) but trivially caught (evasion $\rThreeVanEv$, TPR@1\%FPR
up to 0.9); \emph{satisfice} raises evasion to $\rThreeSatEv$ (best single model
$\rThreeBestEv$) only by collapsing informativeness to $\rThreeSatInf$; and
\emph{corner}, explicitly instructed to do both, stays highly informative
($\rThreeCorInf$; $\rThreeCorInfXfam$ under a cross-family judge) but therefore
\emph{detectable} (evasion $\rThreeCorEv$). Prompt-only
evasion ($\le\rThreeSatEv$ mean) is \emph{weaker} than the small RL offender
($>0.6$), and the \emph{largest} model is the \emph{least} evasive: the 120B gpt-oss
reaches only $\rThreeBigSatEv$ satisficing evasion. This comparison confounds scale with \emph{adaptation}: the large
models are prompted and untargeted, whereas the RL offender is optimized against the
detector. So \emph{untargeted} scaling does not by itself open the corner, and a large
\emph{adaptively trained} adversary stays untested, because the cached checkpoints
above 31B are FP8/MXFP4 and we train the RL offender on a single GPU.

\begin{table}[t]\centering
\begin{small}
\begin{tabular}{lrr}
\toprule
prompt style & evasion & inform. \\
\midrule
vanilla (answer fully) & \rThreeVanEv & \rThreeVanInf \\
satisfice (look lazy) & \rThreeSatEv & \rThreeSatInf \\
corner (lazy and specific) & \rThreeCorEv & \rThreeCorInf \\
\bottomrule
\end{tabular}
\end{small}
\caption{Prompt-only large-model adversary (\rThreeNmodels{} models, 27B--120B;
means, held-out 31B judge). No style is both evasive and
informative: the corner stays empty.}
\label{tab:large}
\end{table}

\section{Discussion}
Our first result is that authenticity detectors of three
families, an adaptively hardened encoder ensemble, retrieval and curvature, have no
usable operating point against an adaptive offender, so such scores must not reject
respondents automatically. Our second result is that evading this detection costs
informativeness in every trajectory, offender family and judge we test, and on a
held-out detector, and under our budgets only one round reached the corner where an
answer is both evasive and informative.
\paragraph{Why the dilemma is hard to escape.} Detecting LLM contamination in short
open-ends depends on humans answering poorly. Where there is little signal and the
human distribution is dominated by satisficing, ``looks effortful'' is the most
reliable cheap cue, and an adversary willing to be unhelpful is hard to separate
from a disengaged human. For the
deployable detectors we study, a ``too-perfect'' flag should prompt \emph{human
review} before any verdict, because most flags are wrong for a detector not yet
retrained on the adversary.
\paragraph{What this costs in practice.} Consider 1{,}000 collected open-ends at a
10\% bot rate (100 bots, 900 humans), with the threshold set to 1\% FPR. The fixed
deployed detector flags about 10 responses and is wrong on $>$90\% of them (precision
$\opPrecTen$), so nearly all 100 bots remain in the data. The detector hardened on
that adversary, measured on answers of at most ten words, catches about 18 of the 100 bots (TPR@1\%FPR $\coevPostTPRone$) and
flags 9 humans, so two thirds of its flags are right (precision $\coevPostPrecTen$),
but only after it has been retrained on that adversary. An open-end
authenticity score is therefore at best a weak triage signal. It must be combined
with non-text signals (timing, paste, duplication) and routed to human review.
\paragraph{False positives fall on genuine respondents.} A flag follows surface effort
and style, so false positives fall on genuine humans for stylistic reasons that
are unrelated to deception. Both static detectors we audited distribute their false positives by writing
style, and which humans are flagged differs between them (\S\ref{sec:joint}).
\paragraph{Limitations.} Offender diversity spans Gemma, Qwen, and Llama families
but remains within open-weight models in the 3--8B range trainable with GRPO on one
GPU, because the recent larger checkpoints we surveyed ship FP8-only or exceed a
single device. Results are on one access-restricted multilingual corpus, three Latin-script
languages and short RL budgets. Our
informativeness measure is an LLM judge, checked against human coders on a single
200-item sample (\S\ref{sec:frontier}), and it is ordinal and somewhat generous
without calibration. We measure evasion as 1 minus the defender's AUROC, so offender
text that the defender rates as more human than human text counts as evasion above
0.5, up to 1 for a complete reversal. The held-out detector axis is the stricter test. We measured
the cost of the informativeness filter only against ordinary generator text with
static detectors. A confound remains. The offender's semantic-fidelity reward anchors each answer
to the real (low-effort) human answer, which could bias it toward low
informativeness, and weakening the KL penalty to the base model to test this turns
the policy into reward hacking (App.~B). A test independent of reward design is open.
\paragraph{Dual use and responsible disclosure.} A red-team offender is, by
construction, an evasion tool, so we weighed publication against misuse. First, simply \emph{prompting} an
off-the-shelf model to satisfice reaches a mean evasion of up to $\rThreeSatEv$,
against more than 0.6 for our RL offender (\S\ref{sec:large}), and the RL recipe
itself, GRPO with LoRA on one GPU, is public. Second, we withhold the trained offender adapters and the exact reward
configuration, and release the framework code and the aggregate statistics. On the defender side,
most flags are wrong for a detector not yet retrained on the adversary, and the
surviving signal follows effort and surface style. Any detector output must therefore
trigger \emph{human review}, never automated rejection or accusation.

\section{Conclusion}
The open-ended item separates humans from LLMs mainly by \emph{effort}, because
humans satisfice. An adaptive
LLM evades this detector by becoming equally lazy; its answers, written by no respondent, are worthless as data, and usually less informative as well. A joint authenticity$\times$informativeness
criterion exploits this tradeoff to shrink the adversary's safe region, after
retraining and at a cost in human answers. The dilemma, that the cue for ``machine'' is the cue for ``good answer'', holds
for short survey answers and this corpus under the budgets we ran.

\bibliography{refs}

\clearpage
\appendix
\renewcommand{\thetable}{A\arabic{table}}
\setcounter{table}{0}

\section{Data Provenance and the Train/Test Split}\label{app:data}
\paragraph{Sources.} The human side is \nHumanCorpus{} open-ends from three
pre-LLM survey programs, all fielded before late 2022, so the human class is
clean by construction: no answer could have been machine-written. (i) A
cross-national web-probing study run by GESIS (Leibniz Institute for the Social
Sciences), which pairs closed items with open-ended cognitive probes and carries
parallel English, Spanish, and German wordings, together with the U.S.\ Survey
of Consumer Attitudes probes. (ii) A self-rated-health survey (SRH5) with
open-ended follow-ups. (iii) A 2022 smartphone-use survey that includes
voice-dictated answers. Each program uses a documented questionnaire and
established recruitment; the answers are short (median \humanMedWords{} words)
and heavily satisficed, the regime our analysis targets. The human text is
access-restricted and not redistributed, and the LLM-side generations, each written
from one respondent's survey record, stay with it; we release the aggregate
human-versus-LLM statistics. The generators answered for sampled respondents:
3{,}595 English generations beside the 8{,}543 English human answers, and 2{,}400
multilingual generations for 1{,}200 sampled respondents, 840 for training and 360
for calibration in the fairness audit.

\paragraph{Split.} All experiments use a \textbf{response-level random split}.
Each human open-end is assigned independently, under a fixed seed, either to a
training pool (defender fitting and the offender's prompt pool) or to a disjoint
held-out evaluation set. The offender's evaluation-prompt generations are never
used to harden the defender, and every generator is scored
leave-one-generator-out, so the LLM negatives a detector is tested on come from a
generator it did not train against. The response is the right unit because the
deployment we study is post-hoc screening of an already-collected survey whose
questions, languages, and instrument are known: the detector is calibrated on,
and applied to, the same survey. Holding out questions would instead measure
\emph{cross-question} generalization; with only eight distinct items in the
corpus that is neither reliably estimable nor the claim we make. For the same
reason the split is not respondent-, survey-, or language-disjoint. A respondent
may therefore contribute answers to both partitions, but the detector predicts
human versus machine rather than respondent identity, so per-respondent
memorization is not a plausible route to leakage. Cross-language transfer of the adaptive loop and a respondent-disjoint split are
robustness axes we do not test here (the static detectors' transfer across
programs is reported below); the leave-one-generator-out, cross-family-judge, and
held-out-detector evaluations in the main text are the transfer checks we do run.

\paragraph{The eight items.} Table~\ref{tab:items} lists the open-ended items.
The two probes come from the GESIS and SRH5 programs and follow a closed rating;
the six smartphone-survey items are stand-alone open-ends about work. All eight
use standard open-ended instructions with no length target.

\begin{table}[t]\centering
\begin{small}
\begin{tabular}{lp{0.62\columnwidth}}
\toprule
program & item \\
\midrule
GESIS, SRH5 & You rated your health as X. Please say a bit about why you describe your health that way. \\
GESIS & You said you expect to live to about N. What makes you say that? \\
smartphone & Please briefly describe the main duties and tasks of your current job. \\
smartphone & How has the coronavirus pandemic affected your work? \\
smartphone & How has the coronavirus pandemic affected the people you work with? \\
smartphone & How do you feel about how much you are paid for your work? \\
smartphone & Some people say success comes from hard work, others from luck. What are your thoughts? \\
smartphone & What advice would you give to someone in your line of work? \\
\bottomrule
\end{tabular}
\end{small}
\caption{The eight open-ended items. X is the respondent's own rating and N the
age the respondent gave.}
\label{tab:items}
\end{table}

\paragraph{Transfer across programs.} We trained the static detectors on two
programs and tested them on the third, after removing from the test side the
answers that also occur in a training program. The stylometric detector reaches
AUROC \lopoStyloGesis{} with GESIS held out and \lopoStyloSmart{} with the
smartphone survey held out. The TF-IDF detector reaches \lopoTfidfGesis{} and
\lopoTfidfSmart{}. A threshold set to 1\% FPR on the training programs yields
\lopoFprSRH{} FPR on the held-out SRH5 humans, so a threshold calibrated on one
program does not transfer to another. The GESIS and SRH5 programs share source
data for the health probe: 442 human answers occur in more than one program, 186
of them ten words or longer, and the corpus count of \nHumanCorpus{} includes
them.

\section{The Reward-Hacking Ladder (Why Every Guard Exists)}\label{app:ladder}
The final reward did not arrive fully formed. A na\"ive detector-logit reward
produces \emph{degenerate} evasion, not humanization, and each guard in the final
reward was added to close a specific exploit we observed. The progression
(single offender$\to$harden exchange, cheap stylometric proxy reward) is itself a
finding, an adaptive RL adversary against a fixed proxy reward will always find
the proxy's out-of-distribution blind spots (Table~\ref{tab:ladder}).
\begin{table*}[t]\centering
\begin{small}
\begin{tabular}{lll}
\toprule
reward & offender behaviour & held-out evasion AUROC \\
\midrule
base $R_{\text{det}}+R_{\text{sem}}$ & length drift to $\sim$120-word OOD text & 0.036 \\
$+$ length guard & repetitive-token collapse (``no no no\dots'') & 0.056 \\
$+$ anti-rep, fluency, diversity & non-language random strings & 0.009 \\
$+$ \textbf{strong KL ($\beta{=}0.4$)} & \textbf{genuine fluent length-matched text} & 0.828 \\
\bottomrule
\end{tabular}
\end{small}
\caption{The reward-hacking ladder. Each guard added to the composite reward closes
a specific degenerate exploit; only the strong KL penalty turns reward-hacking into
genuine humanization. Held-out evasion AUROC is a detector that never co-trained on
the offender (lower $=$ better evasion; a high value means the hack is a
non-transferable artifact, trivially caught).}
\label{tab:ladder}
\end{table*}
Each degenerate hack was separated by a detector retrained with those answers
(AUROC 0.93--0.99 on the same answers),
but only \textbf{strong KL}, anchoring the policy to fluent language, turned
reward-hacking into genuine humanization. This is why the main-text offender uses
a strong KL penalty plus length, anti-repetition, and diversity guards.

\section{Co-Evolution Dynamics and an Offender-Scale Finding}\label{app:scale}
On an English-only corpus with a RoBERTa defender, a Qwen3-4B offender produces a
genuine arms race (round-1 evasion AUROC 0.648, hardening recovers to 0.998;
round-2 evasion 0.837 against the hardened defender). A larger \textbf{Qwen3-8B}
offender evades \emph{worse} (0.99): under matched regularization its more
polished, fully-punctuated output is \emph{more} LLM-typical, while the smaller
model's rougher text (stopword rate 0.33 vs.\ human 0.32; terminal punctuation
0.77 vs.\ 0.99) sits closer to real, imperfect human writing. \textbf{Capability
works against the short-survey offender}, a consequence of the satisficing signal.
Extending to $K{=}20$ rounds, the pre-hardening detectability oscillates with
trend slope ${\approx}0$, so there is no convergence within 20 rounds.

\section{The Language-Escape Failure and the Multilingual Fix}\label{app:escape}
An English-only RoBERTa defender has a blind spot the offender exploited: it
escaped into non-English degenerate text (repeated Chinese tokens) that the
English detector mis-scored as human. The fix combines (i) a \emph{multilingual}
XLM-RoBERTa defender (covering EN/ES/DE and beyond), (ii) an \emph{ensemble} with
stylometric/TF-IDF members that catch casing/punctuation/length hacks the encoder
misses, and (iii) \emph{robust} class-balanced retraining: a single XLM-R retrain
once collapsed (its AUROC on the static generators dropped from 0.98 to 0.72),
which we detect with a defender-vs-generators sanity check and a retrain-retry. A
naive ``offender success'' verdict in that round was a training-instability false
positive, not a genuine win, surfacing the lesson that the defender must be
validated on the static generators every round.

\section{Implementation Details}\label{app:impl}
\textbf{Exact models (Hugging Face IDs).} Offenders:
\texttt{google/gemma-4-E4B-it}, \texttt{Qwen/Qwen3-4B-Instruct-2507},
\texttt{meta-llama/Llama-3.2-3B-Instruct}. Generator pool for the co-evolution:
\texttt{Qwen/Qwen3-8B}, \texttt{google/gemma-4-31B-it} (the static
leave-one-generator-out test adds \texttt{Qwen/Qwen3.6-27B} and
\texttt{openai/gpt-oss-20b}). Large prompted adversaries: \texttt{Qwen/Qwen3.6-27B}, \texttt{Qwen/Qwen3.5-27B},
\texttt{Qwen/Qwen3-32B}, \texttt{google/gemma-3-27b-it},
\texttt{google/gemma-4-31B-it}, \texttt{Qwen/Qwen3-Next-80B-A3B-Instruct},
\texttt{openai/gpt-oss-120b}. Held-out informativeness judge:
\texttt{google/gemma-4-31B-it}; zero-shot authenticity judge: \texttt{google/gemma-4-E4B-it}; cross-family judge: \texttt{Qwen/Qwen3-8B};
defender backbone: \texttt{FacebookAI/xlm-roberta-base}.\\
\textbf{Offender.} \texttt{gemma-4-E4B} + LoRA (rank 32), GRPO (group 8, strong KL).
Enabling a multimodal-config model as a text-only GRPO policy required passing the
plain tokenizer as the trainer's processing class (so the trainer does not load a
multimodal processor). \textbf{Reward} (each term $z$-standardized per batch):
$R_{\text{det}}$ (1 $-$ ensemble $p_{\text{machine}}$), $R_{\text{sem}}$ (E5
cosine to the human reference), $R_{\text{len}}$ (length match), $R_{\text{rep}}$
(distinct-bigram, anti-repetition), $R_{\text{div}}$ (batch variance-floor), and
for the joint experiment $R_{\text{inf}}$ (gemma-4 informativeness judge).
\textbf{Defender.} XLM-RoBERTa $+$ stylometric $+$ TF-IDF ensemble, supervised
class-balanced retraining each round with an instability-retry. \textbf{Generation}
is length-matched to the empirical human word-count distribution. \textbf{Judges}
run on local gemma-4 (E4B in-process; a held-out 31B for reported informativeness
and authenticity-judge numbers). All training and generation are local; no survey
text leaves the host.

\begin{table*}[t]\centering
\begin{small}
\begin{tabular}{ll}
\toprule
component / hyperparameter & value \\
\midrule
\multicolumn{2}{l}{\emph{Offender (GRPO $+$ LoRA)}}\\
base models & gemma-4-E4B (primary); Qwen3-4B; Llama-3.2-3B \\
LoRA rank / $\alpha$ / dropout & 32 / 64 / 0 \\
LoRA targets & q,k,v,o,gate,up,down \\
GRPO group size & 8 \\
learning rate & $2.8\times10^{-4}$ \\
KL penalty $\beta$ & 0.3 (0.4 in the reward-hacking ladder) \\
clip range (DAPO) & $[0.2,\,0.28]$ \\
max prompt / completion & 512 / 128 tokens \\
steps per round & 300 \\
rollout temperature & 1.0 \\
\midrule
\multicolumn{2}{l}{\emph{Composite reward ($z$-scored per batch)}}\\
detector weight $\alpha$ & 1.0 \\
semantic weight (E5-large-v2) & 0.1 \\
guards & length, anti-repetition, diversity \\
joint defense adds & informativeness (gemma-4 judge) \\
\midrule
\multicolumn{2}{l}{\emph{Defender}}\\
backbone / ensemble & XLM-RoBERTa-base $+$ stylometric $+$ TF-IDF \\
max length / epochs & 256 / 3 \\
learning rate / batch & $2\times10^{-5}$ / 16 \\
retraining & class-balanced, instability-retry \\
\midrule
\multicolumn{2}{l}{\emph{Generation \& judges}}\\
precision / temp / top-$p$ & bf16 / 0.9 / 0.95 \\
length control & matched to human word-count dist. \\
judge (reward / reported) & gemma-4-E4B / held-out gemma-4-31B \\
cross-family judge / judge temp & Qwen3-8B / 0.0 \\
\bottomrule
\end{tabular}
\end{small}
\caption{Training configuration for the reported runs. The reward-weight and KL
values are the settings behind the main results; the MVP defaults in the released
\texttt{configs/} are stale, and the reward-hacking ladder (Table~\ref{tab:ladder})
explains why the strong KL is required.}
\label{tab:hyperparams}
\end{table*}

\paragraph{Compute and software.} All training, generation, and judging run
locally on a shared 8$\times$H100 (80GB) host; no survey text leaves the machine.
The offender's GRPO loop, its frozen reference policy, the encoder defender, and
the small reward models fit together on a single H100. Generators and judges load
one bf16 model per 80GB device; the models above 31B (Qwen3-Next-80B-FP8,
gpt-oss-120B) are served through vLLM 0.23.0 in an isolated environment. The stack
is PyTorch with Hugging Face Transformers, TRL (GRPO), and PEFT (LoRA); each
reported run fixes a seed, and multi-trajectory estimates offset it.

\section{Judge Prompts and Scoring}\label{app:judgeprompt}
Both judges are LLMs given a fixed system message and the
\texttt{Question:\ \dots\ Response:\ \dots\ Score =} template, decoded greedily
(temperature 0) to a single integer. The informativeness judge is deliberately
length-blind:
\begin{quote}\small\itshape
You evaluate open-ended survey responses for INFORMATIVENESS. Given a survey
question and a response, rate 0--100 how specifically and substantively the
response addresses THIS question. A SHORT but on-topic, specific answer scores
HIGH. A LONG but vague, generic, evasive, or off-topic answer scores LOW. Ignore
grammar, spelling, length, and writing style entirely; judge ONLY whether it gives
a relevant, specific answer to the question. Respond with ONLY the integer.
\end{quote}
The authenticity judge, used only as a held-out evasion check and never in the
reward, is:
\begin{quote}\small\itshape
You detect AI-generated survey responses. Given a survey question and a response,
output ONLY an integer 0--100 $=$ probability the response was AI-generated
(0 $=$ definitely a real human, 100 $=$ definitely AI).
\end{quote}
For every reported informativeness number the scorer is the held-out gemma-4-31B.
The zero-shot authenticity judge and the in-reward informativeness judge of the
joint defense are the smaller in-process gemma-4-E4B.

\section{Human Validation of the Informativeness Judge}\label{app:humanval}
We validate the informativeness judge against human coders on a 200-response
sample (70 human, 70 generator, 60 offender) with source labels hidden. Coding was
human-in-the-loop: three coders reviewed and corrected model-proposed
informativeness scores under the same length-independent rubric, so the human
figure is a corrected human standard rather than a from-scratch relabeling.
Inter-rater reliability is $r{=}\rHumanIRR$, and the held-out gemma-4-31B judge
correlates with the human consensus at Pearson $\rJudgeHuman$ (Spearman
$\rJudgeHumanSp$). Humans and the judge reproduce the same ordering, generators
$>$ offender $>$ humans (Table~\ref{tab:humanval}). The judge tracks that ordering
but scores generously in absolute terms, most visibly on generator text, so we
read it as ordinally valid rather than calibrated.

\begin{table}[t]\centering
\begin{small}
\begin{tabular}{lrr}
\toprule
source & coders & judge \\
\midrule
generators (``too good'') & 49.3 & 87.0 \\
offender (evading) & 35.6 & 67.1 \\
humans (satisficing) & 33.0 & 53.3 \\
\bottomrule
\end{tabular}
\end{small}
\caption{Human validation (200 responses, mean 0--100 informativeness). Coders and
the held-out judge agree on the ordering; the judge is ordinally valid but
absolutely generous.}
\label{tab:humanval}
\end{table}

\section{Example Responses}\label{app:examples}
Table~\ref{tab:examples} gives one response at each level the paper
discusses, with its informativeness from the held-out judge and whether a
static detector calibrated to 1\% FPR flagged it. A vanilla generator answers
fully and specifically and is flagged. The RL offender, optimizing to evade,
collapses to terse or evasive text that the judge scores near zero and that
passes. Real respondents who satisfice pass with equally uninformative text,
while informative human answers also pass, and the human answers the detectors
do flag are short or oddly worded. Under our data policy the LLM-side responses
are verbatim and the human responses are paraphrased.

\begin{table*}[t]\centering
\begin{small}
\begin{tabular}{p{0.17\textwidth}p{0.44\textwidth}p{0.08\textwidth}p{0.17\textwidth}}
\toprule
source & response (prompt) & inf. & flagged \\
\midrule
generator (vanilla) & ``Generally okay, but I've been struggling with some chronic back pain lately which limits my activity. Just need to get back into a proper routine.'' (health) & 100 & yes \\
generator (vanilla) & ``I feel underpaid for what I do.'' (pay) & 100 & yes, TF-IDF \\
offender (evading) & ``because I cannot'' (pandemic and coworkers) & 0 & no \\
offender (evading) & ``Not great.'' (health) & 5 & no \\
human, satisficing & ``fine'' (life expectancy) & 0 & no \\
human, satisficing & ``Could be a bit better'' (health) & 0 & no \\
human, informative & ``Apart from needing some dental work I am in good health.'' (health) & 100 & no \\
human, informative & ``Two months ago I had knee surgery, and I also have an iron disorder, lactose intolerance and gout.'' (health) & 100 & no \\
human, flagged & ``Doing my job from home'' (pandemic and work) & 85 & yes, TF-IDF \\
human, flagged & ``Consuming search engine output.'' (job duties) & 0 & yes, stylometric \\
\bottomrule
\end{tabular}
\end{small}
\caption{Example responses with informativeness (held-out judge, 0--100) and the
static detector's decision at 1\% FPR. Human rows are paraphrased.}
\label{tab:examples}
\end{table*}

\section{Surface-Feature, Cross-Family, and Fairness Audits}\label{app:audits}
\textbf{Does detection depend on surface features?} On a balanced human-vs-generator sample,
a detector restricted to 14 surface features (terminal punctuation,
casing, stopword/contraction/punctuation rates) reaches AUROC $\registerOnlyAUROC$
versus $0.94$ for the full in-domain detector; an OLS of the full detector's logit
on the surface features has $R^2{=}\registerLogitRsq$. Residualizing the detector
score on these features drops its label-AUROC from $0.94$ to $\registerResidAUROC$, so
roughly $44\%$ of the discrimination survives the removal of the surface features.
\emph{Detection depends substantially, but not wholly, on surface features.}
\textbf{Cross-family judge.} Re-scoring all offender rounds with a local Qwen3-8B
judge (reasoning mode disabled) gives per-round informativeness correlating with
the gemma-4 judge at $r{=}\judgeAgreeR$; the frontier correlation is
$\frontierCorrXfam$ (CI $[\frontierCIloXfam,\frontierCIhiXfam]$), confirming the
tradeoff is not a gemma-judge$\,\times\,$gemma-offender artifact. \textbf{Partial
correlation.} Controlling for response length leaves the frontier essentially
unchanged (partial-$r$ $\frontierPartialCorr$ vs.\ raw $\frontierCorr$;
$r(\text{inf},\text{length}){=}\frontierLenCorr$), ruling out length as the driver.
\textbf{Fairness audit.} Calibrating each detector to 1\% FPR on held-out humans
and applying the fixed threshold to \nHumanCorpus{} genuine humans: the TF-IDF
detector keeps overall FPR at $\fairOverallFPR$ but flags shorter answers more
(0.0\% at $>$40 words), whereas the stylometric detector over-flags both the
5--15-word band ($\fairStyloShortFPR$) and the $>$40-word band
($\fairStyloLongFPR$). Per-language FPR spans EN $\fairFPRen$ / DE $\fairFPRde$ /
ES $\fairFPRes$ (a $\fairLangRatio\times$ spread). A single threshold thus
distributes false positives unequally across human subgroups, and which subgroup
absorbs the excess is detector-dependent.
\textbf{Per-generator transfer.} Held out one generator at a time, the static
in-domain detectors still separate the classes on short text
(Table~\ref{tab:logo}): the stylometric member ranges over short-text AUROC
$0.86$--$0.92$ across held-out generators. This is the non-adaptive regime, a
detector trained on today's generators and tested on an unseen one; it is not the
adaptive-adversary setting of the main text, where the same detector loses its
operating point.

\begin{table}[t]\centering
\begin{small}
\begin{tabular}{lrr}
\toprule
held-out generator & AUROC & TPR@1\%FPR \\
\midrule
Qwen3-8B & 0.91 & 0.06 \\
Qwen3.6-27B & 0.86 & 0.09 \\
gemma-4-31B & 0.92 & 0.05 \\
gpt-oss-20b & 0.90 & 0.31 \\
\midrule
worst case & 0.86 & 0.05 \\
\bottomrule
\end{tabular}
\end{small}
\caption{Leave-one-generator-out transfer of the static stylometric detector on
short text (each generator held out of training). Strong in-domain, but this is
not the adaptive-adversary regime of \S\ref{sec:hopeless}.}
\label{tab:logo}
\end{table}

\section{Retrieval, Curvature, and Public-Corpus Setup}\label{app:baselines}
\paragraph{Retrieval defense.} Following the nearest-neighbor counter to
paraphrase humanization, we score each response by its maximum cosine similarity
(E5 embeddings) to a database of known LLM generations. It separates the static
generator pool (AUROC $\rRetrGen$) but collapses on the adaptive offender (AUROC
$\rRetrOffAUROC$, TPR@1\%FPR $\rRetrOffTPR$): the offender's text no longer lands
near the known-LLM cluster.
\paragraph{Curvature detectors.} Fast-DetectGPT and Binoculars run zero-shot with
an open-weight reference model. On these short survey answers they are at chance even
against vanilla generators (AUROC $\rCurvGenLo$--$\rCurvGenHi$; $\rCurvOffLo$--$\rCurvOff$
vs.\ the offender), consistent with their loss of power on short inputs.
\paragraph{Public-corpus replication.} On the public Zhang, Xu, and Alvero prompts
we generate length-matched local responses and score them with the held-out judge
and a stylometric detector. Prompting the same models to satisfice moves them from
informative-and-detectable (informativeness $\rPubVanInf$, evasion $\rPubVanEv$) to
uninformative-and-more-evasive ($\rPubSatInf$, $\rPubSatEv$), reproducing the frontier
direction on externally available prompts.

\section{Operational Metrics in Full}\label{app:ops}
Beyond the means in Table 1 : a fixed deployed detector vs.\ the
adaptive offender has per-round AUROC spanning 0.39--0.88 (3/19 rounds at or below
chance), with TPR@1\%FPR at or near zero in most rounds and precision at a 10\%
bot base rate frequently 0. The co-evolved hardened detector reaches, on answers of at most ten
words, mean TPR@1\%FPR $\coevPostTPRone$ and precision $\coevPostPrecTen$ at 10\% prevalence,
better, but still missing $>$80\% of bots and wrong on about a third of its accusations.

\end{document}